\documentclass[letterpaper]{article}
\usepackage[preprint]{aaai2027}
\usepackage[hyphens]{url}
\usepackage{graphicx}
\usepackage{natbib}
\usepackage{caption}
\usepackage{amsmath,amssymb,mathtools}
\usepackage{booktabs}
\usepackage{multirow}
\usepackage{makecell}

\title{ChartSplat: Local Geometry from Correspondences for Feedforward Gaussian Splatting}
\author{
    Jinqian Yang\textsuperscript{\rm 1},
    Yichen Wu\textsuperscript{\rm 2}\corresponding,
    Zhiwu Wang\textsuperscript{\rm 3},
    Wanhua Li\textsuperscript{\rm 4},\\
    Renzhen Wang\textsuperscript{\rm 3},
    Xiangchu Feng\textsuperscript{\rm 1},
    Xixi Jia\textsuperscript{\rm 1}\corresponding
}
\affiliations{
    \textsuperscript{\rm 1}Xidian University, China\\
    \textsuperscript{\rm 2}Harvard University, USA\\
    \textsuperscript{\rm 3}Xi'an Jiaotong University, China\\
    \textsuperscript{\rm 4}Nanyang Technological University, Singapore\\
    wuyichen.am97@gmail.com, xxjia@xidian.edu.cn
}

\begin{document}

\maketitle

\begin{abstract}
Feedforward 2D Gaussian splatting reconstructs scenes from two posed images by predicting Gaussian centers in each source view. Since training is mainly driven by target-view reconstruction, these centers receive weak and indirect geometric supervision. To strengthen center supervision, sparse cross-view correspondences offer reliable triangulated points, but this geometry is available only at matched pixels. The remaining challenge is to propagate such match-level geometry to nearby unmatched centers on the same surface. We propose ChartSplat, which converts each verified match into a local surface chart and propagates its geometric signal to neighboring centers during training. ChartSplat constructs a shared local chart and two independently sampled source-side center sets, and supervises their centers with three complementary constraints: seed localization anchors the matched 3D point, plane adherence constrains unmatched centers within the local chart, and cross-view set alignment couples the two center distributions. The resulting geometry updates are selectively routed through a bounded center-correction branch. At inference, all chart construction and routing modules are removed, preserving the original feedforward pipeline with only the learned correction branch. Extensive experiments demonstrate that ChartSplat provides consistent and transferable gains. On RE10K, it surpasses SurfSplat by 0.46 dB in average PSNR, improving all overlap groups. It further achieves the best PSNR among the compared posed-input methods on ACID, DTU, and ScanNet.

\end{abstract}

\section{Introduction}
\label{sec:intro}
3D Gaussian Splatting represents scenes with explicit primitives that support high-quality rendering and efficient rasterization, but its original formulation optimizes a separate representation for each posed scene \citep{kerbl2023gaussian}.
Feed-forward Gaussian splatting amortizes this cost by predicting renderable representations directly from sparse posed inputs \citep{charatan2024pixelsplat,chen2024mvsplat,xu2025depthsplat}. We study the posed two-view setting, where known cameras make cross-view correspondences useful geometric cues. In the SurfSplat-style architecture used here, each source image produces a dense Gaussian field, and the two fields are merged for target-view rendering \citep{he2026surfsplat}. This design is efficient, but it requires the two source fields to encode compatible local geometry before compositing.

\begin{figure}[t]
\centering
\includegraphics[width=\columnwidth]{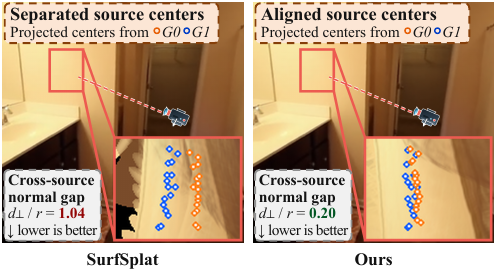}
\caption{Cross-view center consistency on a selected RE10K example. Target-view projections from $G_0$ (orange) and $G_1$ (blue) remain separated with SurfSplat but align more closely with ChartSplat. For the displayed chart, $d_{\perp}/r$ denotes the normal-direction separation between source centroids, normalized by the tangent-plane RMS radius.}
\label{fig:motivation}
\end{figure}

The standard target-view photometric loss is applied after the two source fields are jointly rendered. It supervises the final image, but only indirectly constrains the centers and local surface structure within each field. Existing geometric priors improve local structure within a prediction \citep{hosseinzadeh2025g3splat}, and correspondence-based methods directly align matched Gaussian attributes \citep{yang2026macsplat}. However, local priors do not explicitly couple the two source fields, and matched constraints remain sparse. In our setting, each verified correspondence can be triangulated into a reliable 3D anchor, yet this anchor directly supervises only the matched pixels. Nearby centers on the same physical surface still receive no match-based target. As a result, the two source fields can remain locally inconsistent even when their joint rendering appears plausible, as shown in Figure~\ref{fig:motivation}.

\begin{figure}[t]
\centering
\includegraphics[width=0.95\columnwidth]{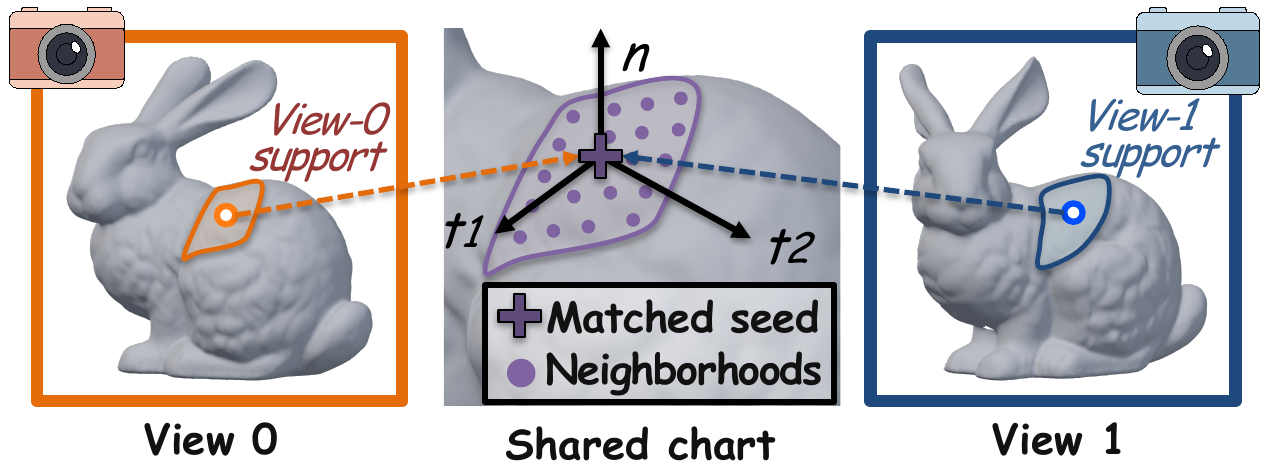}
\caption{Operational chart construction. A verified match joins two view-specific supports into one connected, approximately planar 3D region with a shared tangent frame $(t_1,t_2,n)$. Neighboring centers need not correspond.}
\label{fig:chart_concept}
\end{figure}

ChartSplat addresses this gap by propagating each triangulated anchor to neighboring unmatched centers over a validated local surface. A fixed image window is unreliable because it may cross depth boundaries or mix disconnected geometry. To fully exploit local geometric structure, we instead define a chart to be a bounded, connected, approximately planar region jointly supported by the source views, furnished with a shared tangent frame (Fig.~\ref{fig:chart_concept}). Inspired by local reference-plane parameterizations of point-set surfaces \citep{alexa2003computing}, this chart provides a common coordinate system for comparing centers from the two source fields. The two fields contribute independently sampled local center sets in the shared frame, only the seed pair is required to correspond. This makes unmatched centers comparable through local statistics without introducing dense pointwise correspondences.

Reliable chart construction alone is not sufficient, even after cross-view validation has succeeded. A valid local surface can still produce a noisy geometry update, or an update that conflicts with the current photometric descent direction. The strength of a useful geometry update also varies across centers, scenes, and training stages. ChartSplat therefore separates geometry proposal from update control. Chart losses produce candidate center gradients, and photometric routing controls their center-level acceptance and scene-level magnitude before applying them through a bounded Chart Adapter.
During training, each verified match supplies two seed pixels and one triangulated anchor. ChartSplat grows connected regions from the seeds, validates compatible local planes across the two source views, and forms a detached chart with a shared tangent frame. The chart supervises two independently sampled source-side center sets with three constraints: seed localization anchors the matched centers to the triangulated point, plane adherence propagates the surface constraint to nearby unmatched centers, and cross-view set alignment matches the local distributions in the tangent frame. Chart construction is detached, so the geometric losses act only on predicted centers rather than on matching, triangulation, or region growth. Accordingly, ChartSplat changes how centers are supervised, not how primitives are allocated or rendered.

All matching, chart construction, and routing operations are used only during training. At inference, ChartSplat keeps the feed-forward predictor, Chart Adapter, and renderer. On RE10K, ChartSplat improves average PSNR by $0.46$ dB and reduces LPIPS by $0.0050$ relative to the official SurfSplat checkpoint, with gains across all overlap groups. The RE10K-trained model also achieves the highest PSNR among the compared posed-input methods on ACID, DTU, and ScanNet without target-dataset adaptation. To sum up, our main contributions are:
\begin{itemize}
\item
We introduce seeded local-chart supervision, which propagates each verified match's triangulated geometry to neighboring unmatched centers without dense pointwise correspondence.

\item
We propose photometric routing, which filters candidate geometry gradients at the center level, caps their scene-level magnitude, and applies them through a bounded Chart Adapter.

\item
We demonstrate consistent gains over SurfSplat on RE10K and strong no-adaptation transfer to ACID, DTU, and ScanNet.
\end{itemize}

\section{Related Work}
\label{sec:related}

\noindent \textbf{Feedforward Splat Prediction and Surface Priors.} Feedforward splatting amortizes the per-scene optimization of 3D Gaussian Splatting by predicting a renderable representation directly from sparse images \citep{kerbl2023gaussian}. In the posed setting, pixelSplat predicts pixel-indexed Gaussians from image pairs, MVSplat introduces plane-sweep cost volumes, and DepthSplat combines multiview matching with monocular depth features \citep{charatan2024pixelsplat,chen2024mvsplat,xu2025depthsplat}. Pose-relaxed methods such as Splatt3R \citep{smart2024splatt3r}, NoPoSplat \citep{ye2025noposplat}, FreeSplatter \citep{xu2025freesplatter}, and AnySplat \citep{jiang2025anysplat} operate on uncalibrated inputs and differ in whether camera geometry is estimated explicitly. We focus on the posed two-view setting, where one dense primitive field is predicted from each source image and the two fields are merged for rendering.

Recent work has improved how primitives are allocated or regularized. Off The Grid, SparseSplat, AnchorSplat, and TokenGS move beyond fixed pixel-aligned prediction through adaptive locations, density control, anchor-based prediction, or token-based decoding \citep{moreau2026offgrid,zhang2026sparsesplat,zhang2026anchorsplat,ren2026tokengs}. Another line strengthens surface structure. 2D Gaussian Splatting and Gaussian Surfels use planar primitives
\citep{huang20242dgs,dai2024gaussiansurfels}. SurfaceSplat couples Gaussian splatting with implicit surface reconstruction \citep{gao2025surfacesplat}, SurfSplat introduces surface-
continuity priors \citep{he2026surfsplat}, SurfelSplat uses sampling-aware surfel adaptation and cross-view feature aggregation \citep{dai2025surfelsplat}, and $G^3$Splat imposes local orientation constraints \citep{hosseinzadeh2025g3splat}. MAtCha Gaussians represents scene geometry as an atlas of persistent charts rendered with 2D Gaussian surfels
\citep{guedon2025matcha}. ChartSplat is complementary to these designs: it keeps the base pixel-indexed fields and renderer, and instead improves the local supervision of predicted centers.

\noindent \textbf{External Geometry for Sparse View Splatting.} Geometry foundation models provide useful cross-view cues for sparse-view reconstruction. DUSt3R \citep{wang2024dust3r} predicts aligned pointmaps, MASt3R \citep{leroy2024mast3r} augments pointmaps with matching descriptors and confidence, and VGGT jointly estimates cameras, depths, pointmaps, and tracks \citep{wang2025vggt}. These outputs can be distilled as dense geometric targets, incorporated into predictors, or used as sparse anchors. For example, PM Loss aligns predicted geometry to pretrained pointmaps with a 3D Chamfer objective, and TriaGS uses differentiable triangulation consensus for rendered surface points \citep{shi2026pmloss,tran2026triags}.
ChartSplat uses external geometry only at the seed level. A verified MASt3R match provides a triangulated anchor, and ChartSplat expands this sparse point cue into local supervision through connected source regions and cross-view plane validation. This converts reliable but sparse correspondence geometry into supervision for nearby centers without direct matches. The matcher and chart-construction pipeline are used only during training.

\noindent \textbf{Cross View Consistency and Gradient Control.} Cross-view consistency has been explored at different spatial scales. MeshSplat aligns point clouds unprojected from predicted depths with a confidence-weighted Chamfer loss, while RegGS estimates a global $\mathrm{Sim}(3)$ registration between independently reconstructed Gaussian mixtures \citep{chang2026meshsplat,cheng2025reggs}. These methods operate on global point sets or scene-level alignment. ChartSplat instead builds local charts around reliable seeds and compares source-side center sets within the same local surface support.

A related match-based primitive method is MAC-Splat \citep{yang2026macsplat}, which uses high-confidence correspondences to align the position, shape, and appearance of matched Gaussian pairs. ChartSplat uses correspondence only to define the seed of a local chart. The surrounding centers are sampled independently from connected source regions, may differ in number, and do not require pointwise correspondence. Thus, the supervision unit changes from matched primitive pairs to local center sets anchored by one reliable match.
Most geometry-guided methods add auxiliary objectives with preset scalar weights \citep{hosseinzadeh2025g3splat,shi2026pmloss,chang2026meshsplat}. ChartSplat instead treats the chart objective as a source of candidate geometry gradients. These gradients are weighted at the center level according to photometric agreement and capped relative to the scene-level photometric-gradient norm. This separates where geometry is reliable from how strongly it should affect reconstruction training.

\section{Motivation}
\noindent \textbf{Feed-forward 2DGS.} Given two posed source views,
\begin{equation*}
\mathcal{S}=\{(I_s,C_s)\}_{s=0}^{1},
\end{equation*}
where $I_s$ is the $s$-th source image and \(C_s\) denotes the known camera, the predictor \(F_\theta\) outputs a Gaussian primitive for every pixel of every source view. We denote the primitive predicted at pixel \(i\) of view \(s\) by
\begin{equation*}
g_i^s = F_\theta(\mathcal S)_{s,i},
\quad s\in\{0,1\},\ i\in\Omega .
\end{equation*}
Collecting all primitives from view $s$ gives the source field
\begin{equation*}
    G_s =\{g_i^s\}_{i\in\Omega}.
\end{equation*}
Thus $G_0$ and $G_1$ are the two fields predicted from the two source images. Each primitive $g_i^s$ contains a 3D center $\mu_i^s\in\mathbb R^3$ and rendering attributes such as opacity, scale, orientation, and appearance. This work focuses on the geometric supervision of the centers $\mu_i^s$.

The two fields are merged and rendered from a target camera $C_t$:
\begin{equation*}
    \hat I_t=\mathcal R(G_0 \uplus G_1; C_t),
\end{equation*}
where $\uplus$ denotes the union of primitives from the two source fields. The base training objective is
\begin{equation*}
    \mathcal L_{\mathrm{rgb}}
=
\mathcal L_{\mathrm{mse}}(\hat I_t,I_t)
+
\lambda_p \mathcal L_{\mathrm{lpips}}(\hat I_t,I_t),
\end{equation*}
where $\mathcal L_{\mathrm{mse}}$ is the pixel-wise mean squared error, $\mathcal L_{\mathrm{lpips}}$ is the perceptual LPIPS loss \citep{zhang2018lpips}.

\noindent \textbf{Supervision gap.} The target-view loss supervises the rendered union $G_0\uplus G_1$ after compositing. It constrains the final image, but only indirectly constrains the individual centers in each source field. It also does not explicitly compare the local center geometry of the two fields before rendering. Verified cross-view matches provide stronger geometric cues. Let $\mathcal M$ be the set of verified matches, where each match{ }
\begin{equation*}
    m=(u_m^0,u_m^1)\in\mathcal M,
\end{equation*}
links one pixel in each source view. Using the known cameras, the matched pixels are triangulated into a 3D anchor $a_m$. This anchor gives a direct point target for the two seed centers $\mu_{u_m^0}^0$ and $\mu_{u_m^1}^1$. However, this supervision remains sparse: nearby centers on the same physical surface usually have no verified correspondence and receive no point target. ChartSplat addresses this gap by propagating each anchor's geometry from its seed pixels to neighboring unmatched centers on the same local surface, while controlling how the resulting center updates interact with reconstruction training.

\section{Method: ChartSplat}
\label{sec:method}
\begin{figure*}[t]
\centering
\includegraphics[width=\textwidth]{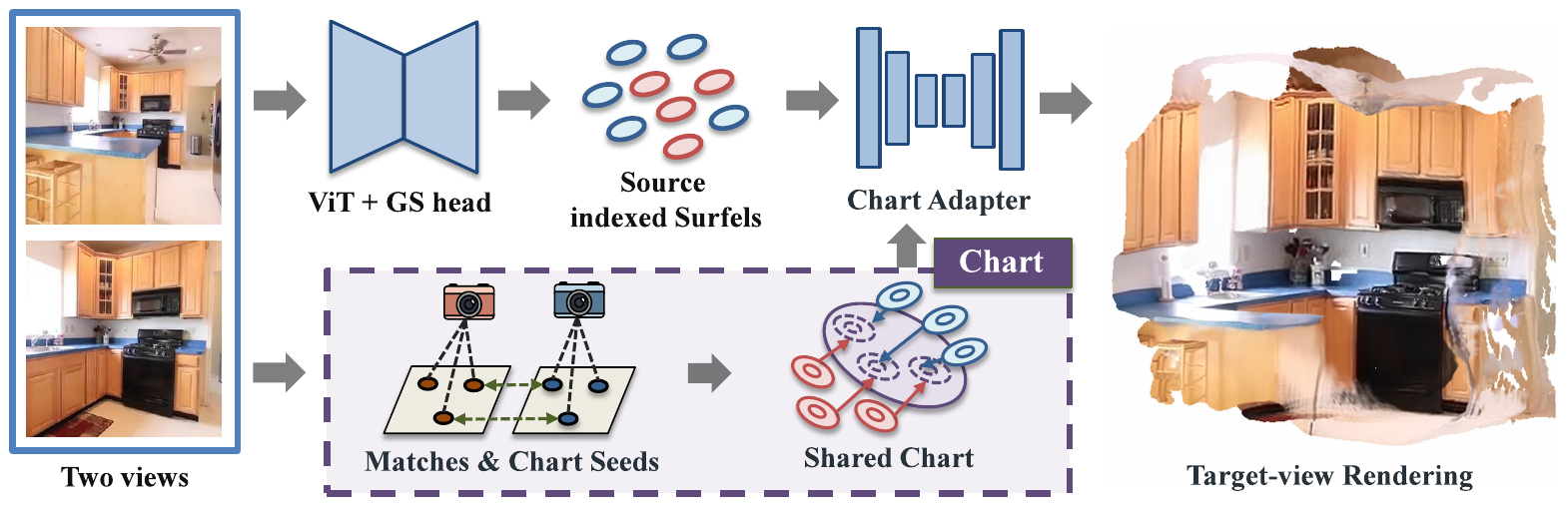}
\caption{Overview of ChartSplat. $G_0$ and $G_1$ are the source-indexed fields. Verified matches provide anchors; connected regions and compatible planes define the shared chart. Source-side center sets are sampled independently from its common support, and MSE-guided routing filters and scales the resulting geometry updates through the Chart Adapter.}
\label{fig:chartsplat_pipeline}
\end{figure*}

The proposed ChartSplat converts sparse match supervision into local surface supervision for Gaussian centers (Fig.~\ref{fig:chartsplat_pipeline}). For each verified match $m=(u_m^0,u_m^1)$, we triangulate the two seed pixels into a 3D anchor $a_m$.
Around this anchor, we build a detached local chart supported by both source views.
The chart supervises nearby corrected centers from the two source fields, without requiring dense correspondence between them.
The resulting geometry update is treated as a proposal and is routed through a bounded center adapter using photometric gradients.

\subsection{Bounded Center Correction}
This module defines the centers supervised by ChartSplat. Rather than moving 3D centers freely, we predict small residuals in each source camera ray: an image-plane displacement and a relative depth change. This keeps corrections local and limits the effect of noisy geometric proposals. All chart losses act on the corrected centers, while opacity, scale, orientation, and appearance remain supervised by rendering.

For primitive $g_i^s$, let $x_i^{s,0}\in[0,1]^2$ and $d_i^{s,0}>0$ be the base image coordinate and ray depth predicted by the backbone. The corresponding base center is
\begin{equation*}
    \mu_i^{s,0}=\Pi^{-1}(x_i^{s,0}, d_i^{s,0}; C_s),
\end{equation*}
where $\Pi^{-1}$ denotes camera unprojection.

Given the predictor feature $z_i^s$, a lightweight adapter $A_\phi$ predicts image-coordinate and depth residuals:
\begin{equation*}
(r_i^{s,xy}, r_i^{s,d})=A_\phi(z_i^s).
\end{equation*}
The corrected coordinate, depth, and center are
\begin{equation*}
    \tilde x_i^s = x_i^{s,0} + \mathrm{diag}(W^{-1},H^{-1})\tau_{xy}\tanh(r_i^{s,xy}),
\end{equation*}
\begin{equation*}
\tilde d_i^s= d_i^{s,0}\left[1+\tau_d\tanh(r_i^{s,d})\right],
\qquad
\mu_i^s=\Pi^{-1}(\tilde x_i^s,\tilde d_i^s;C_s).
\end{equation*}

Here, $W,H$ are the image width and height, and $\tau_{xy},\tau_d$ bound the image displacement and relative depth change.
The final layer of $A_\phi$ is initialized to zero, so $\mu_i^s=\mu_i^{s,0}$ at the start of training.
Only centers are corrected; opacity, scale, orientation, and appearance remain supervised by the rendering losses.

\subsection{Local Chart Construction}
A verified match gives a reliable 3D point, but not the extent or orientation of the surrounding surface.
ChartSplat constructs a local chart only when both source views support a consistent surface around the anchor.
Starting from the seed pixels, we grow connected regions using detached base geometry and appearance cues, fit one provisional plane in each view, and keep the match only if the two planes agree near the anchor.
The accepted planes define a shared chart used only during training.

Let $\bar p_i^s$ be the detached base 3D point of primitive $g_i^s$. A provisional plane is fitted to each region:
\begin{equation*}
    (o_m^s,n_m^s)=\mathrm{PlaneFit}\big(\{\bar p_i^s:i\in R_m^s\}\big).
\end{equation*}
The match is retained only when the two planes are stable and agree in orientation and offset near the anchor \(a_m\).
The accepted matches form \(\mathcal K\subseteq\mathcal M\).
For each \(m\in\mathcal K\), the compatible planes define a shared local chart with normal \(n_m\), tangent basis \(U_m\in\mathbb R^{3\times2}\), scale \(\ell_m\), and common support.

To obtain the common support, detached region points are projected to the tangent frame,
\begin{equation*}
    \xi_{m,i}^s=U_m^\top(\bar p_i^s-a_m).
\end{equation*}
We intersect the two projected supports and keep only points inside the shared area. From each source view, we sample a local center set
\begin{equation*}
    J_m^s \subset R_m^s,
\end{equation*}
with the seed pixel $u_m^s$ always retained. The two sets $J_m^0$ and $J_m^1$ are sampled independently and need not have pointwise correspondence.

\subsection{Chart-Based Center Supervision}
\begin{figure}[t]
\centering
\includegraphics[width=\columnwidth]{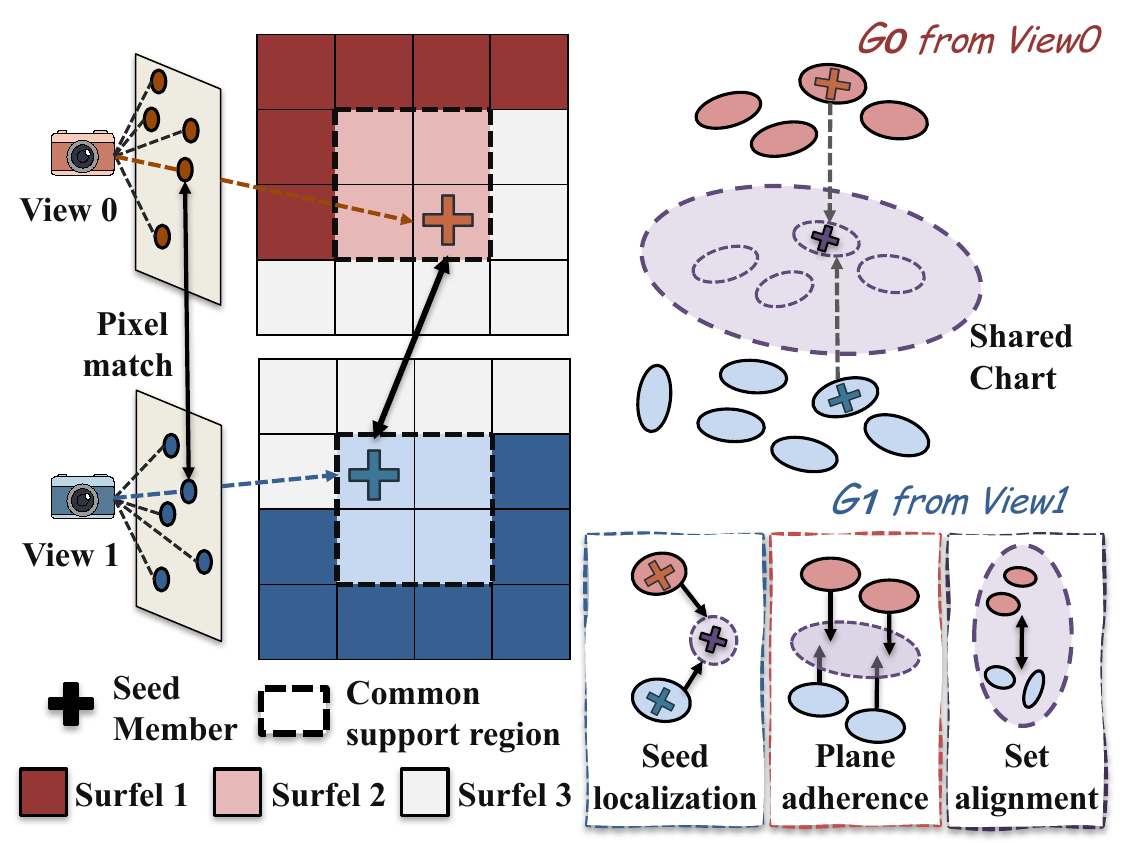}
\caption{Seeded local-chart supervision. A verified match yields anchor \(a_m\); detached connected regions and compatible planes define a shared chart. Corrected centers from \(G_0\) and \(G_1\) are independently sampled in its common support, so only the seeds correspond.
\(\mathcal{L}_{\mathrm{seed}}\), \(\mathcal{L}_{\mathrm{plane}}\), and
\(\mathcal{L}_{\mathrm{set}}\) respectively anchor the seeds, penalize
chart-normal residuals, and align tangent-plane means and covariances.}
\label{fig:local_chart}
\end{figure}

Each accepted chart supervises the corrected centers $\mu_i^s$ in three ways (Fig.~\ref{fig:local_chart}).
First, seed localization anchors the two matched centers to the triangulated point:
\begin{equation*}
\mathcal L_{\mathrm{seed}}
=
\frac{1}{2|\mathcal K|}
\sum_{m\in\mathcal K}\sum_{s=0}^{1}
h_\delta
\left(
\frac{\|\mu_{u_m^s}^s-a_m\|_1}{3(\sigma_m+\epsilon)}
\right),
\end{equation*}
where $h_\delta$ is the Huber loss and $\sigma_m$ is the detached triangulation error scale.

Second, plane adherence propagates the local surface constraint to unmatched centers:
\[
\mathcal L_{\mathrm{plane}}
=
\frac{1}{2|\mathcal K|}
\sum_{m\in\mathcal K}\sum_{s=0}^{1}
\frac{1}{|J_m^s|}
\sum_{i\in J_m^s}
h_\delta
\left(
\frac{n_m^\top(\mu_i^s-a_m)}{\ell_m+\epsilon}
\right).
\]
This term constrains displacement along the chart normal while leaving tangent motion free.

Third, set alignment compares the two source-side center distributions in the chart tangent frame.
For \(i\in J_m^s\), define
\[
y_{m,i}^s=\frac{U_m^\top(\mu_i^s-a_m)}{\ell_m}.
\]
Let \(\bar y_m^s\) and \(Q_m^s\) be the empirical mean and regularized covariance of \(\{y_{m,i}^s:i\in J_m^s\}\).
The set loss is
\[
\mathcal L_{\mathrm{set}}
=
\frac{1}{|\mathcal K|}
\sum_{m\in\mathcal K}
\left[
\|\bar y_m^0-\bar y_m^1\|_2^2
+
\lambda_{\mathrm{cov}}
d_B^2(Q_m^0,Q_m^1)
\right],
\]
where \(d_B^2\) denotes the squared Bures--Wasserstein distance between the regularized covariance matrices~\citep{bhatia2019bures}.

The chart geometry loss is
\[
\mathcal L_{\mathrm{geo}}
=
\lambda_{\mathrm{seed}}\mathcal L_{\mathrm{seed}}
+
\lambda_{\mathrm{plane}}\mathcal L_{\mathrm{plane}}
+
\lambda_{\mathrm{set}}\mathcal L_{\mathrm{set}}.
\]

\subsection{Photometric Routing and Training}
The chart objective provides a geometry proposal, but a valid chart is not always beneficial for the current rendering update.
Its gradient may be noisy or may conflict with the photometric gradient.
We therefore route the chart gradient instead of adding $\mathcal L_{\mathrm{geo}}$ directly to the training loss.
Routing weights center updates according to their agreement with the photometric gradient and caps their total magnitude at the scene level.
Let
\[
g_i^g=\frac{\partial \mathcal L_{\mathrm{geo}}}{\partial \mu_i}
\]
be the candidate geometry gradient, and let \(g_i^r\) be the MSE center gradient.
We compute a center-level agreement weight \(\gamma_i\) from the cosine similarity between \(g_i^g\) and \(g_i^r\), and a scene-level scale \(s\) from a relative norm cap.
The routed geometry vector is
\[
\tilde g_i^g=\eta(t)\,s\,\gamma_i\,g_i^g,
\]
where \(\eta(t)\) is a warmup factor.
Full definitions of \(\gamma_i\), \(s\), thresholds, and detach rules are given in the supplementary material.

Finally, let \(\Delta\mu_i^\phi\) be the adapter displacement recomputed with detached base coordinates and cameras.
The routed vector is injected through the proxy loss
\[
\mathcal L_{\mathrm{route}}
=
\frac{1}{B}
\sum_{b=1}^{B}
\sum_i
(\Delta\mu_{bi}^{\phi})^\top
\mathrm{sg}(\tilde g_{bi}^{g}),
\]
which implements the desired vector-Jacobian product through the adapter.
The final training objective is
\[
\mathcal L_{\mathrm{train}}
=
\mathcal L_{\mathrm{mse}}
+
\lambda_p\mathcal L_{\mathrm{lpips}}
+
\mathcal L_{\mathrm{route}}.
\]

Matching, triangulation, region growth, chart construction, and routing are used only during training.
At inference, ChartSplat keeps only the feed-forward predictor, the bounded center adapter, and the renderer.

\section{Experiments}
\label{sec:experiments}

\subsection{Experimental Protocol}
\label{sec:exp:protocol}

\paragraph{Datasets and metrics.} We train ChartSplat on RE10K~\citep{zhou2018stereo} and evaluate on the $5{,}601$ valid scenes in the RE10K evaluation index released by NoPoSplat~\citep{ye2025noposplat} at $256\times256$ resolution. We also evaluate RE10K-trained ChartSplat on ACID~\citep{liu2021infinitenature}, DTU~\citep{jensen2014dtu}, and ScanNet~\citep{dai2017scannet} without target-dataset adaptation, covering outdoor aerial, object-centered, and indoor scenes. We report PSNR for pixel fidelity, SSIM~\citep{wang2004ssim} for structural similarity, and LPIPS~\citep{zhang2018lpips} for perceptual distance. Following the same protocol, we quantify source-pair overlap as the minimum of the two directional fractions of pixels whose RoMa~\citep{edstedt2024roma} confidence exceeds $0.005$. Small ($[5\%,30\%)$), Medium ($[30\%,55\%)$), and Large ($[55\%,80\%]$) contain $1{,}403$, $2{,}565$, and $1{,}630$ scenes, respectively; Average uses all 5,601 scenes, including three
below 5\% overlap.

\begin{figure*}[t]
\centering
\includegraphics[width=\textwidth]{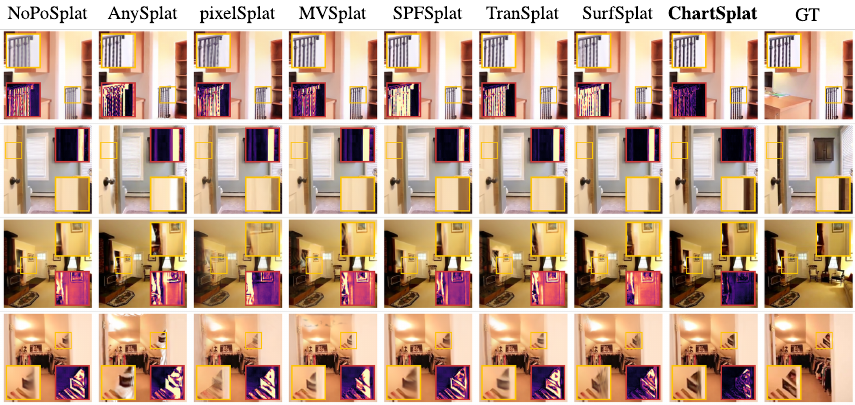}
\caption{Selected RE10K comparisons. Yellow boxes and yellow-bordered insets mark the same RGB region; red-bordered insets show pixelwise mean absolute RGB error against the target. All examples use the same $[0,0.3]$ error scale.}
\label{fig:re10k_qualitative}
\end{figure*}

\paragraph{Model configuration.} We use SurfSplat ViT-L as the base predictor, including its Depth Anything V2 ViT-L monocular backbone~\citep{yang2024depth}. Training uses $200{,}000$ steps on four RTX 5090 GPUs with a per-GPU batch of $6$, giving a global batch of $24$ and $4.8$ million training~examples. This matches the backbone, image resolution, and total training-example budget reported for SurfSplat ViT-L. Each ChartSplat model, including every ablation variant, is trained independently from the common initialization; none is fine-tuned from a trained ChartSplat model or the released SurfSplat checkpoint. During training, frozen MASt3R extracts candidate cross-view correspondences~\citep{leroy2024mast3r}; its parameters receive no ChartSplat gradient. Verified matches seed connected region growth and chart construction. These MASt3R-based verification tests are detached from optimization and do not use the RoMa confidence, which is used only to form the evaluation overlap groups. At inference, the feed-forward predictor retains the learned center correction branch, while MASt3R, triangulation, region growth, chart construction, and routing are no longer executed.

\paragraph{Comparison methods.} We evaluate official author checkpoints with their recommended inference settings. SurfSplat denotes its official Depth Anything V2 ViT-L checkpoint~\citep{he2026surfsplat}. MVSplat, pixelSplat, and TranSplat are known-pose feedforward Gaussian predictors~\citep{chen2024mvsplat,charatan2024pixelsplat,zhang2025transplat}. NoPoSplat, SPFSplat, and AnySplat broaden the comparison to systems with different camera inputs or training assumptions~\citep{ye2025noposplat,huang2025spfsplat,jiang2025anysplat}. For consistent evaluation, all checkpoints use the same dataset indices, output resolution, and fixed metric implementation.

\subsection{In-Domain Comparison on RE10K}
\label{sec:exp:re10k}

\begin{table*}[t]
\centering
\begingroup
\setlength{\tabcolsep}{2mm}
\begin{tabular}{@{}lcccc@{}}
\toprule
Method & Small & Medium & Large & Average \\
\midrule
AnySplat
& 15.8871 / 0.5760 / 0.3349
& 18.4373 / 0.6323 / 0.2632
& 21.3229 / 0.6999 / 0.1949
& 18.6383 / 0.6379 / 0.2613 \\
MVSplat
& 20.3681 / 0.7249 / 0.2509
& 23.7972 / 0.8131 / 0.1745
& 27.4360 / 0.8841 / 0.1176
& 23.9972 / 0.8117 / 0.1770 \\
pixelSplat
& 20.0421 / 0.7076 / 0.2743
& 23.5469 / 0.8042 / 0.1865
& 26.9991 / 0.8762 / 0.1260
& 23.6736 / 0.8010 / 0.1908 \\
TranSplat
& 21.0360 / 0.7477 / 0.2352
& 24.1973 / 0.8236 / 0.1676
& 27.6069 / 0.8861 / 0.1160
& 24.3977 / 0.8228 / 0.1695 \\
NoPoSplat
& 22.5295 / 0.7848 / 0.2109
& 24.9212 / 0.8404 / 0.1606
& 27.4445 / 0.8842 / 0.1199
& 25.0565 / 0.8392 / 0.1614 \\
SPFSplat
& 22.8985 / 0.7922 / 0.2008
& 25.3355 / 0.8474 / 0.1529
& 27.9500 / 0.8936 / 0.1132
& 25.4859 / 0.8470 / 0.1533 \\
SurfSplat
& 22.8196 / 0.7998 / 0.1931
& 25.3987 / 0.8528 / 0.1433
& 28.4061 / 0.9015 / 0.1030
& 25.6279 / 0.8537 / 0.1441 \\
\midrule
\textbf{ChartSplat}
& \textbf{23.5467 / 0.8084 / 0.1847}
& \textbf{25.8468 / 0.8578 / 0.1387}
& \textbf{28.6412 / 0.9037 / 0.1006}
& \textbf{26.0839 / 0.8587 / 0.1391} \\
\bottomrule
\end{tabular}
\endgroup
\caption{RE10K novel-view synthesis on the official 5,601-scene index. Each
cell reports PSNR$\uparrow$/SSIM$\uparrow$/LPIPS$\downarrow$ at native
$256\times256$ resolution. Small/Medium/Large are overlap-difficulty groups.
Best reported values are bold.}
\label{tab:main_re10k}
\end{table*}

Table~\ref{tab:main_re10k} reports results on the full RE10K index and its overlap groups. ChartSplat ranks first among the reported Average results on all three metrics and improves over the official SurfSplat checkpoint in every group. Higher PSNR is accompanied by higher SSIM and lower LPIPS; the pixel-fidelity gains therefore do not come at the expense of structural or perceptual quality. The ablations below then contrast the correction branch, sparse seeds, local charts, and the photometric routing mechanism.

The PSNR gain over SurfSplat decreases from $+0.73$ dB for Small overlap to $+0.45$ dB for Medium and $+0.24$ dB for Large, while SSIM and LPIPS follow the same ordering. The larger gain at Small overlap is notable because these pairs expose less shared image area for correspondence extraction. One explanation for the narrowing is metric compression in the easier high-overlap regime: SurfSplat's gaps to all three known-pose baselines also shrink from Small to Large. These effects pull in opposite directions, suggesting that ChartSplat is especially useful when view evidence is sparse while remaining effective across source-view relationships and overlap conditions.

In the selected examples, Fig.~\ref{fig:re10k_qualitative} shows smaller, more localized RGB errors around repeated edges, door frames, and thin boundaries. The error reductions cluster around fine structures rather than broad appearance changes. This spatial concentration is consistent with the local correction design, which propagates supervision within chart neighborhoods.

\subsection{Transfer to Other Datasets}
\label{sec:exp:crossdataset}

\begin{table}[t]
\centering
\begingroup
\setlength{\tabcolsep}{1mm}
\begin{tabular*}{\columnwidth}{@{\extracolsep{\fill}}llccc@{}}
\toprule
Dataset & Method & PSNR$\uparrow$ & SSIM$\uparrow$ & LPIPS$\downarrow$ \\
\midrule
\multirow{5}{*}{ACID}
& SurfSplat & 24.6329 & 0.7350 & 0.2205 \\
& MVSplat     & 25.5079 & 0.7724 & 0.2005 \\
& pixelSplat  & 25.2957 & 0.7623 & 0.2120 \\
& TranSplat   & 25.6216 & \textbf{0.7765} & 0.1966 \\
& \textbf{ChartSplat} & \textbf{25.7676} & 0.7710 & \textbf{0.1941} \\
\cmidrule(lr){1-5}
\multirow{5}{*}{DTU}
& SurfSplat & 14.5718 & 0.5122 & 0.3283 \\
& MVSplat     & 14.5451 & 0.5366 & 0.3237 \\
& pixelSplat  & 14.7784 & 0.5193 & 0.3552 \\
& TranSplat   & 14.5555 & \textbf{0.5433} & 0.3134 \\
& \textbf{ChartSplat} & \textbf{14.9506} & 0.5224 & \textbf{0.3106} \\
\cmidrule(lr){1-5}
\multirow{5}{*}{ScanNet}
& SurfSplat & 20.2699 & 0.7220 & \textbf{0.3078} \\
& MVSplat     & 18.7920 & 0.6895 & 0.3231 \\
& pixelSplat  & 19.4178 & 0.6952 & 0.3318 \\
& TranSplat   & 19.1960 & 0.7054 & 0.3129 \\
& \textbf{ChartSplat} & \textbf{20.3149} & \textbf{0.7238} & 0.3082 \\
\bottomrule
\end{tabular*}
\endgroup
\caption{Zero-shot cross-dataset novel-view synthesis using RE10K-trained
known-pose models without dataset-specific adaptation. Best reported values within
each dataset are bold.}
\label{tab:cross_dataset}
\end{table}

Table~\ref{tab:cross_dataset} evaluates ChartSplat and official RE10K-trained comparison checkpoints on ACID, DTU, and ScanNet without target-dataset adaptation. It includes only known-pose, RE10K-trained models, all evaluated on the same target views with a common output resolution and fixed metric implementation across all datasets.

ChartSplat attains the highest PSNR on all three transfer datasets. It also achieves the lowest LPIPS on ACID and DTU and the highest SSIM on ScanNet, while TranSplat leads SSIM on ACID and DTU and SurfSplat leads LPIPS on ScanNet. The complementary metrics refine this result: pixel fidelity is the most consistent advantage, whereas structural and perceptual rankings vary by dataset. Even under this variation, ChartSplat leads one complementary metric on every target. DTU, whose object-centered capture differs substantially from RE10K real-estate videos, has the lowest absolute PSNR and the narrowest inter-method PSNR spread, yet ChartSplat retains the PSNR lead.

\subsection{Ablation Studies}
\label{sec:exp:ablation}

\begin{table}[t]
\centering
\begingroup
\setlength{\tabcolsep}{1mm}
\begin{tabular*}{\columnwidth}{@{\extracolsep{\fill}}llccc@{}}
\toprule
Variant & Components & PSNR$\uparrow$ & SSIM$\uparrow$ & LPIPS$\downarrow$ \\
\midrule
Adapter Only
& A & 25.7942 & \underline{0.8543} & 0.1451 \\
Seed Only
& A+S+R & \underline{25.8335} & 0.8529 & \underline{0.1412} \\
No Routing
& A+S+C & 25.5989 & 0.8518 & 0.1459 \\
\textbf{Full ChartSplat}
& A+S+C+R & \textbf{26.0839} & \textbf{0.8587} & \textbf{0.1391} \\
\bottomrule
\end{tabular*}
\endgroup
\caption{Protocol-matched ablations on RE10K Average at 200k steps. A, S, C, and R denote the adapter, seed localization, chart construction with the plane/set terms, and the full photometric controller, respectively. No Routing retains proxy injection but disables R. Bold/underlined entries are best/second-best.}
\label{tab:ablation}
\end{table}

All variants are trained independently using the same initialization recipe and share the backbone, data split, optimizer, schedule, evaluation protocol, and three random seeds; Table~\ref{tab:ablation} reports their mean. The center-correction architecture is fixed across all variants. \emph{Adapter Only} (A) trains the correction branch under the rendering
objectives alone and serves as the capacity-matched reference. \emph{Seed Only} (A+S+R) applies routed seed localization to all verified matches, without chart construction, plane adherence, or set alignment. In \emph{No Routing} (A+S+C) and \emph{Full ChartSplat} (A+S+C+R), seed localization and the chart terms act on matches that pass chart validation. No Routing applies unit center and scene weights with no warmup, injecting the unscaled proposal through the same correction-path proxy, whereas Full ChartSplat activates the complete photometric controller.

Full ChartSplat attains the best value on all three metrics, gaining $0.29$ dB PSNR over the capacity-matched Adapter Only reference. Since Adapter Only contains the same correction branch, the improvement comes from the supervision-and-control design rather than added prediction capacity. Seed Only improves PSNR and LPIPS over that reference but lowers SSIM from $0.8543$ to $0.8529$. This split response shows that isolated anchors improve pixel and perceptual fidelity without the same gain in structural similarity. The complete chart-based configuration recovers SSIM and produces the best result on every metric.

Holding the raw geometry proposal fixed, No Routing does not improve on Adapter Only on any metric, whereas Full improves on No Routing by $0.49$ dB PSNR. This reversal shows that the geometry proposal and its delivery must be considered jointly: unscaled injection from the first step is unfavorable, whereas agreement weighting, scene-level norm control, and warmup make the same proposal effective. The controller therefore reconciles local surface guidance with the evolving reconstruction objective.
\section{Conclusion and Limitations}

ChartSplat transforms verified cross-view matches into local surface supervision for posed two-view feed-forward 2DGS. Triangulated seeds anchor corrections, compatible connected regions form shared charts, and plane/set constraints coordinate independently sampled centers. MSE-guided routing adapts the chart proposal to the rendering objective before it reaches the bounded correction branch. Chart construction remains training-only; inference retains the feed-forward predictor, learned correction branch, and renderer.

Across RE10K, ChartSplat improves every reported metric over the official SurfSplat checkpoint in all overlap regimes, and it records the highest PSNR on ACID, DTU, and ScanNet without adaptation. Across the ablations, sparse seeds give partial gains, the complete chart-based configuration achieves the best structural similarity, and photometric routing turns the same raw proposal from unfavorable to beneficial. The full model benefits from both local surface supervision and controlled optimization.

ChartSplat currently targets posed pairs and planar neighborhoods; occlusions, dynamics, thin boundaries, and curvature reduce coverage. Future work will study multiview, nonplanar charts and direct geometric diagnostics.

\section*{Acknowledgments}
This work was supported by the National Natural Science Foundation of China
under Grants 62372359, 62306233, and 62676018, the Natural Science Basic Research Program
of Shaanxi under Program No.~2026JC-YXQN-031, and the Xidian University Specially
Funded Project for Interdisciplinary Exploration under Grant TZJHF202513.
We gratefully acknowledge support from the Xidian University High~Performance Computing Center.

\bibliography{references}

\end{document}